\documentclass[letterpaper]{article} % DO NOT CHANGE THIS
\usepackage[preprint]{aaai2027}  % DO NOT CHANGE THIS
\usepackage[hyphens]{url}  % DO NOT CHANGE THIS
\usepackage{graphicx} % DO NOT CHANGE THIS
\usepackage{natbib}  % DO NOT CHANGE THIS AND DO NOT ADD ANY OPTIONS TO IT
\usepackage{caption} % DO NOT CHANGE THIS AND DO NOT ADD ANY OPTIONS TO IT
\usepackage{algorithm}
\usepackage{algorithmic}

\usepackage{newfloat}
\usepackage{listings}
\DeclareCaptionStyle{ruled}{labelfont=normalfont,labelsep=colon,strut=off} % DO NOT CHANGE THIS
\floatstyle{ruled}
\newfloat{listing}{tb}{lst}{}
\floatname{listing}{Listing}

\usepackage{booktabs}
\usepackage{multirow}

\usepackage{amsmath}
\usepackage{amssymb}

\title{DREP: Diffusion Response and Evolution Profiles for Multivariate Time Series Anomaly Detection}
\author{
    Xu Su,
    Tao Jin,
    Guohao Wang,
    Zhengwei Gu,
    Shanqing Yu,
    Qi Xuan,
    Songtao Peng
}
\affiliations{
    Zhejiang University of Technology, Hangzhou, China\\
}

\begin{document}

\maketitle

\begin{abstract}
Multivariate time series anomaly detection (MTSAD) is essential for the reliable monitoring of complex systems. Existing methods generally derive anomaly scores from forecasting, reconstruction, or imputation errors. However, these estimation errors are influenced not only by abnormality but also by model generalization and observation complexity, which limits their reliability. Although diffusion models provide rich information at multiple diffusion states, existing diffusion-based methods still rely mainly on final or aggregated estimation errors. We propose DREP, a Diffusion Response and Evolution Profiles framework that detects anomalies by assessing whether timestamp-wise diffusion behavior conforms to normal patterns. DREP constructs deterministic data-to-noise trajectories through DDIM inversion and retains noise-prediction responses at multiple states. A Trajectory Response Profile summarizes state-wise responses, while a Trajectory Evolution Profile characterizes changes between adjacent states. By aggregating over diffusion states and variables while preserving timestamp positions, DREP forms trajectory descriptors and models normal behavior with a Gaussian mixture model for point-wise scoring. Experiments on five real-world datasets show that DREP achieves the highest average F1 score of 94.95\% among the compared methods. Ablation studies further validate intermediate diffusion evidence, the complementarity of the two profiles, and timestamp preservation.
\end{abstract}


\section{Introduction}

Modern industrial and cyber-physical systems generate high-dimensional multivariate time series through multiple interdependent sensor streams. Multivariate time series anomaly detection (MTSAD) aims to identify anomalous timestamps or intervals and is essential for industrial monitoring, cloud services, spacecraft telemetry, and fraud detection. Reliable anomaly detection supports early intervention and fault diagnosis, thereby reducing operational risks and economic losses \cite{Hundman2018LSTM,zhang2019deep,shen2020timeseries,Yang2023DCdetector}. Because anomalies are rare and costly to annotate, MTSAD is commonly studied in an unsupervised setting, where only normal observations are available for training. Under this setting, the detection model needs to learn normal patterns from normal training data and accordingly construct an anomaly criterion capable of distinguishing normal from anomalous timestamps.

A widely used strategy is to estimate observations through forecasting, reconstruction, or imputation and construct anomaly scores from the differences between the estimated and observed values. Forecasting methods predict future values from past observations, reconstruction methods recover the input sequence, and imputation methods infer masked values from the remaining observations \cite{Hundman2018LSTM,Su2019OmniAnomaly,Audibert2020USAD,ImDiffusion2023,DiffAD2023}. Although these methods estimate different targets, they commonly use the difference between the estimated and observed values as the anomaly score. We refer to such differences collectively as estimation errors. This criterion assumes that normal observations can be accurately estimated, whereas observations that deviate from normal patterns produce larger estimation errors. However, a key challenge with this criterion is that estimation errors are influenced not only by the abnormality of the observations themselves, but also by the model's generalization capability and the inherent complexity of the observations. Specifically, a powerful model may also estimate anomalous observations accurately, resulting in small errors and missed detections \cite{DSCAD2025}. Conversely, complex but normal changes may be estimated poorly, resulting in large errors and false alarms \cite{ICDiffAD2026}.

To address this challenge, recent studies have begun to construct anomaly criteria directly from latent representations, temporal associations, or variable dependency patterns learned during modeling, rather than from final estimation errors \cite{shen2020timeseries,Yang2023DCdetector,Liu2025GCAD}. These studies demonstrate that information formed within the model can provide anomaly evidence independently of estimation errors. Inspired by this direction, we further ask whether state-dependent information formed during the diffusion process can likewise be transformed into an independent anomaly criterion. 

In recent years, diffusion models have been introduced into MTSAD because of their ability to model complex data distributions and their progressive denoising mechanism. Existing studies have exploited intermediate outputs, self-conditioning signals, and cross-step structures to improve anomaly detection \cite{ImDiffusion2023,DSCAD2025,DSAC2026}, indicating that the multi-step diffusion process contains potentially useful state-dependent information. Specifically, as the diffusion state changes, the noise prediction network produces a response conditioned on the current state, providing a basis for examining model behavior across the diffusion process.

\begin{figure}[t]
    \centering
    \includegraphics[width=\columnwidth]{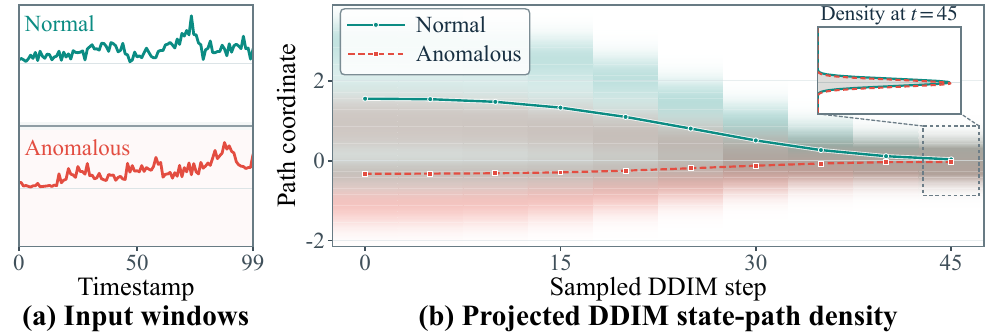}
    \caption{
    Evolution of normal and anomalous time-series windows under
    deterministic DDIM inversion.
    (a) Representative input windows from the same SMD entity.
    (b) Projected DDIM state paths at \(t=0,5,\ldots,45\).
    All states are jointly projected onto a shared one-dimensional
    coordinate for visualization, where the shaded bands and curves
    denote group densities and mean paths, respectively.
    The two groups follow distinct intermediate paths but substantially
    overlap at \(t=45\).
    }
    \label{fig:motivation}
\end{figure}

Based on this property, we further investigate whether noise predictions at different diffusion steps and their variations across steps can provide new discriminative information for anomaly detection. To this end, we compare the evolution of diffusion states for normal and anomalous windows as the noise level gradually increases. As shown in Figure~\ref{fig:motivation}(b), although both groups progressively approach similar high-noise states, they evolve along clearly different paths at intermediate stages. At the final sampled state \(t=45\), the projected state distributions of the two groups exhibit substantial overlap.

Motivated by this observation, we propose DREP, which replaces
estimation-error-based scoring with normality assessment of
diffusion-process behavior. Instead of comparing an estimated
value with the observation, DREP determines whether the model
behavior associated with each timestamp is consistent with the
patterns learned from normal data.
To observe how this behavior changes throughout the diffusion
process, DREP follows each input through an ordered sequence of
progressively noisier states. This sequence is constructed using
deterministic DDIM inversion, which associates each input window
with a fixed data-to-noise trajectory. Along this trajectory, the
Trajectory Response Profile (TRP) summarizes the model responses
produced at different states, while the Trajectory Evolution
Profile (TEP) summarizes how these responses change as the process
proceeds. Both profiles aggregate information across diffusion
states and variables while preserving the original timestamp
positions, thereby converting diffusion-process behavior into
timestamp-level descriptions. Finally, a Gaussian mixture model
fitted only on normal training descriptors defines normal response
behavior, and test timestamps that are unlikely under this
distribution receive higher anomaly scores. Thus, DREP detects
anomalies according to whether their diffusion behavior conforms
to normal patterns, rather than whether their values can be
accurately reconstructed or imputed. Our main contributions are summarized as follows:
\begin{itemize}
    \item We reveal that normal and anomalous time-series windows
    exhibit distinct evolution across intermediate diffusion states.
    To the best of our knowledge, this is the first work to formulate
    state-wise noise predictions and their cross-state changes as
    timestamp-preserving anomaly evidence for point-wise MTSAD.

    \item We propose DREP, which constructs deterministic
    data-to-noise trajectories through DDIM inversion and models
    timestamp-preserving response and evolution profiles for
    point-wise anomaly scoring.

    \item Experiments on five real-world datasets show that DREP
    achieves the highest average F1 score of 94.95\% among the
    compared methods. Ablation studies and visualizations further
    validate the intermediate diffusion evidence, profile
    complementarity, and timestamp preservation.
\end{itemize}

\section{Related Work}

\subsection{Multivariate Time Series Anomaly Detection}

Existing unsupervised MTSAD methods differ primarily in the information used to construct anomaly scores. A major family estimates observations and detects anomalies from the resulting discrepancies. Forecasting-based methods, such as LSTM-based detectors \cite{Hundman2018LSTM}, GDN \cite{Deng2021GDN}, and MTAD-GAT \cite{Zhao2020MTADGAT}, predict future observations from historical data. Reconstruction-based methods, including OmniAnomaly \cite{Su2019OmniAnomaly}, USAD \cite{Audibert2020USAD}, and TranAD \cite{Tuli2022TranAD}, recover input sequences and identify anomalies according to reconstruction errors. Despite their different architectures and estimation targets, these methods generally derive their final anomaly scores from discrepancies between estimated and observed values. However, estimation errors may be unreliable because a powerful model can accurately estimate anomalous observations, whereas complex normal patterns may produce large errors.

Another line of research constructs anomaly criteria directly from representations or dependency patterns learned during modeling. THOC \cite{shen2020timeseries} identifies anomalies according to the distance between test representations and a normal hypersphere center. DCdetector \cite{Yang2023DCdetector} measures the inconsistency between temporal representations obtained from different views, while GCAD \cite{Liu2025GCAD} detects deviations of test-time causal dependencies from normal causal patterns. These methods demonstrate that information learned during modeling can provide anomaly evidence independently of final estimation errors. Building on this direction, DREP investigates state-conditioned responses produced across diffusion states and their cross-state evolution, and converts them into timestamp-preserving evidence for point-wise MTSAD.

\subsection{Diffusion Models and Path-wise Anomaly Evidence}

Diffusion models learn complex data distributions through progressive noising and denoising and have recently been applied to MTSAD. Most existing methods use this process to improve observation estimation. ImDiffusion \cite{ImDiffusion2023} and DiffAD \cite{DiffAD2023} recover masked observations through diffusion-based imputation. D3R \cite{D3R2023} decomposes non-stationary series before diffusion reconstruction, while MODEM \cite{MODEM2025} performs coarse-to-fine reconstruction across multiple resolutions. ICDiffAD \cite{ICDiffAD2026} further improves reconstruction consistency through an adjusted noise schedule and conditioning mechanism. Despite their different designs, these methods mainly identify anomalies from final or aggregated reconstruction and imputation errors.

Recent studies have begun to exploit information from intermediate diffusion steps. ImDiffusion \cite{ImDiffusion2023} aggregates stage-wise imputation results from multiple denoising steps. DSCAD \cite{DSCAD2025} uses intermediate results to construct self-conditioning information, FIDiff \cite{FIDiff2026} fuses intermediate outputs and aggregates detection results across steps, and DSAC \cite{DSAC2026} extracts structural anomaly information from self-attention topologies at different diffusion steps. These methods demonstrate the value of intermediate diffusion information, but mainly use it for output aggregation, denoising guidance, or auxiliary structure characterization rather than modeling timestamp-preserving response trajectories.

Path-wise diffusion information has also been explored in broader anomaly and out-of-distribution detection. Multiscale Score Matching \cite{MSMA2021} uses score magnitudes at multiple noise levels, Diffusion Time Estimation \cite{DTE2024} measures the diffusion time associated with an input, and DiffPath \cite{DiffPath2024} characterizes the rate of change and curvature along diffusion paths. Despite these advances, how to translate path-wise diffusion information into timestamp-preserving anomaly evidence for point-wise MTSAD remains largely unexplored. DREP addresses this gap by preserving the response of each timestamp across diffusion states and jointly modeling state-wise responses and their cross-state evolution.

\begin{figure*}[t]
    \centering
    \includegraphics[width=0.92\textwidth]{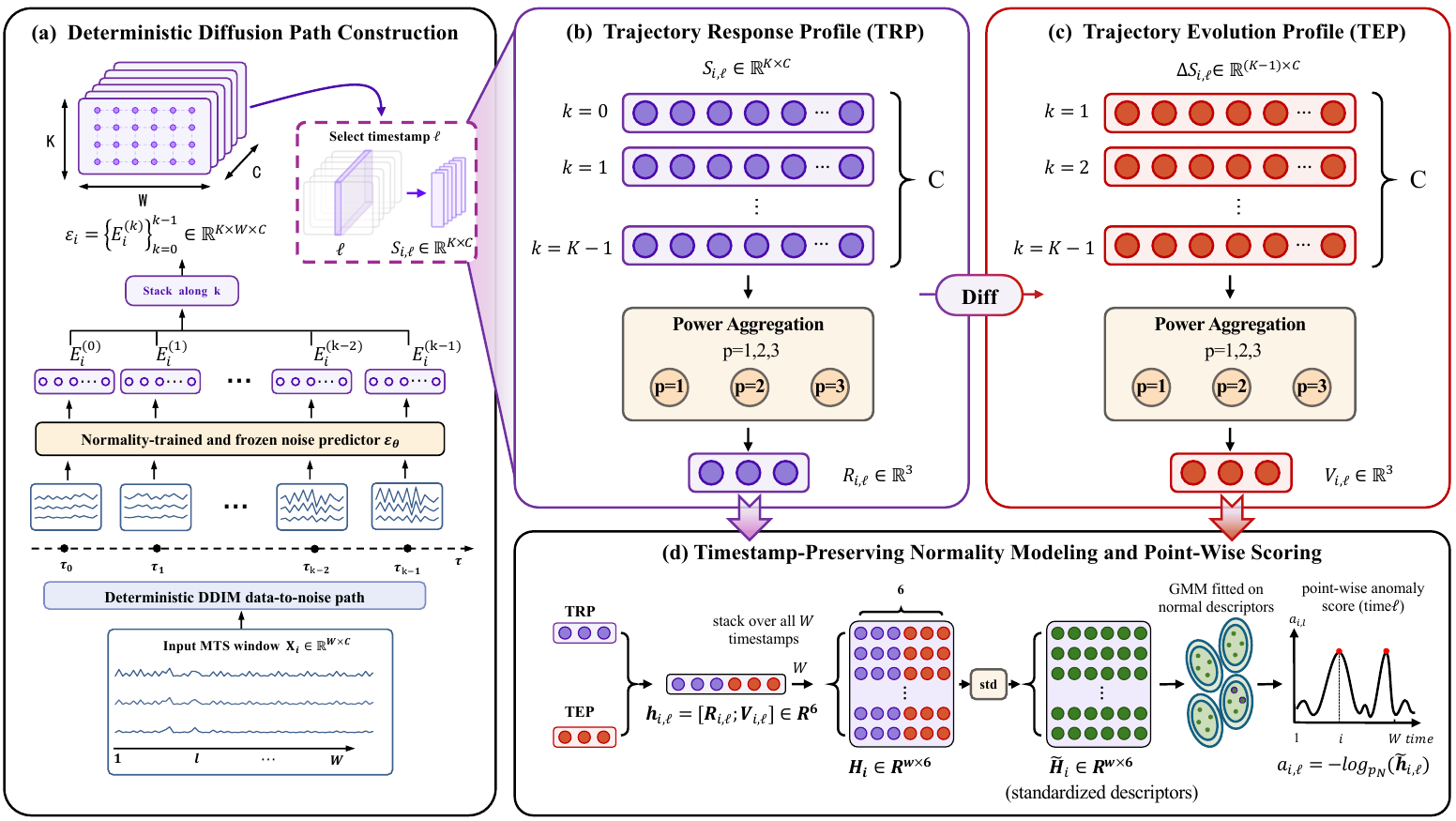}
    \caption{
The overall framework of DREP.
(a) A frozen noise-prediction model constructs a deterministic DDIM data-to-noise trajectory and extracts intermediate responses.
(b) TRP summarizes timestamp-wise response profiles, while
(c) TEP characterizes response changes between adjacent diffusion states.
(d) The resulting descriptors are standardized and modeled by a GMM fitted only on normal training data for point-wise anomaly scoring.
}
    \label{fig:drep_framework}
\end{figure*}

\section{Method}

\subsection{Problem Formulation}

Let
$\mathbf{X}^{\mathrm{tr}}\in\mathbb{R}^{N_{\mathrm{tr}}\times C}$
and
$\mathbf{X}^{\mathrm{te}}\in\mathbb{R}^{N_{\mathrm{te}}\times C}$
denote the training and test multivariate time series,
respectively, where $C$ is the number of variables. The
training sequence contains only normal observations, whereas
the test sequence may contain anomalies. Each timestamp is
represented by $\mathbf{x}_t\in\mathbb{R}^{C}$, and its
point-wise label $y_t\in\{0,1\}$ is used only for evaluation.

We extract $M$ windows of length $W$ from each sequence.
Let $S$ denote the window stride used at the corresponding
stage, and let $b_i=1+(i-1)S$ denote the starting index of
the $i$-th window. The corresponding input
window is
\begin{equation}
\mathbf{X}_{i}
=
\left[
\mathbf{x}_{b_i},
\ldots,
\mathbf{x}_{b_i+W-1}
\right]^{\top}
\in\mathbb{R}^{W\times C}.
\label{eq:window_extraction}
\end{equation}

Given anomaly-free training windows, our objective is to
learn normal diffusion-trajectory behavior and assign each
timestamp in the test sequence an anomaly score. The final
output is a point-wise score sequence
$\mathbf{s}\in\mathbb{R}^{N_{\mathrm{te}}}$, where a larger
score indicates a stronger deviation from normal trajectory
behavior. The overall framework of DREP is illustrated in Figure~\ref{fig:drep_framework}, and its main components are detailed in the following subsections.

\subsection{Normality-Oriented Diffusion Trajectory Construction}

Given an MTS window $\mathbf{X}_i\in\mathbb{R}^{W\times C}$,
we first train a standard noise-prediction diffusion model using
anomaly-free training windows. After training, the model is
frozen and used to construct a deterministic, input-conditioned
data-to-noise trajectory. Rather than relying on an endpoint
reconstruction, we retain the intermediate model responses along
this trajectory for subsequent point-wise characterization.
Throughout this subsection, $\mathbf{X}_i$ denotes the
unperturbed window under consideration,
$\widetilde{\mathbf{X}}_i^{(n)}$ denotes its stochastic
perturbation at diffusion index $n$, and
$\mathbf{X}_i^{(\tau_k)}$ denotes the $k$-th state constructed
along the deterministic trajectory.

\paragraph{Noise-prediction learning.}
Let $\{\beta_n\}_{n=0}^{T-1}$ denote a predefined noise
schedule, with
$\alpha_n=1-\beta_n$ and
$\bar{\alpha}_n=\prod_{j=0}^{n}\alpha_j$.
For a randomly sampled diffusion index
$n\in\{0,\ldots,T-1\}$ and Gaussian noise
$\boldsymbol{\epsilon}\sim\mathcal{N}(\mathbf{0},\mathbf{I})$,
the randomly perturbed training window is constructed as
\begin{equation}
\widetilde{\mathbf{X}}_i^{(n)}
=
\sqrt{\bar{\alpha}_n}\mathbf{X}_i
+
\sqrt{1-\bar{\alpha}_n}\boldsymbol{\epsilon}.
\label{eq:forward_perturbation}
\end{equation}
The noise predictor
$\boldsymbol{\epsilon}_{\theta}$ is optimized using the
standard DDPM objective \cite{Ho2020DDPM}:
\begin{equation}
\mathcal{L}_{\mathrm{noise}}
=
\mathbb{E}_{\mathbf{X}_i,n,\boldsymbol{\epsilon}}
\left[
\left\|
\boldsymbol{\epsilon}
-
\boldsymbol{\epsilon}_{\theta}
\left(
\widetilde{\mathbf{X}}_i^{(n)},n
\right)
\right\|_2^2
\right].
\label{eq:noise_prediction_loss}
\end{equation}

Since the model is trained exclusively on anomaly-free windows,
the frozen predictor provides a normality-oriented response
reference at different diffusion levels.

\paragraph{Deterministic data-to-noise trajectory.}
Random forward perturbation does not establish a reproducible
trajectory for a given observation. We therefore construct an
input-specific path using deterministic DDIM-style inversion.
DDIM reuses the noise predictor trained with the DDPM objective
without requiring additional training \cite{Song2021DDIM}.

We select $K$ increasing diffusion indices
$0=\tau_0<\tau_1<\cdots<\tau_{K-1}\leq T-1$
and initialize the trajectory from the observed window as
$\mathbf{X}_i^{(\tau_0)}=\mathbf{X}_i$.
Here, $\tau_0=0$ denotes the minimum indexed noise level in
the implementation. Since
$\bar{\alpha}_{\tau_0}$ is close to one under the adopted
noise schedule, we use the clean input window as the numerical
initialization of this minimum-noise state. At the $k$-th sampled state, the model
response and the corresponding clean-window estimate are
computed as
\begin{equation}
\begin{aligned}
\mathbf{E}_i^{(k)}
&=
\boldsymbol{\epsilon}_{\theta}
\left(
\mathbf{X}_i^{(\tau_k)},\tau_k
\right),\\
\widehat{\mathbf{X}}_{i,0}^{(k)}
&=
\frac{
\mathbf{X}_i^{(\tau_k)}
-
\sqrt{1-\bar{\alpha}_{\tau_k}}\,
\mathbf{E}_i^{(k)}
}{
\sqrt{\bar{\alpha}_{\tau_k}}
}.
\end{aligned}
\label{eq:path_response}
\end{equation}

The next, noisier state is obtained through the deterministic
DDIM update \cite{Song2021DDIM}:
\begin{equation}
\mathbf{X}_i^{(\tau_{k+1})}
=
\sqrt{\bar{\alpha}_{\tau_{k+1}}}\,
\widehat{\mathbf{X}}_{i,0}^{(k)}
+
\sqrt{1-\bar{\alpha}_{\tau_{k+1}}}\,
\mathbf{E}_i^{(k)},
\label{eq:ddim_inversion}
\end{equation}

where \(k=0,\ldots,K-2\). No additional random noise is introduced;
thus, a fixed input, predictor, and diffusion-index sequence determine
a unique trajectory with reproducible intermediate responses
\cite{DiffPath2024}.

To expose the structure of the deterministic trajectory, we
rewrite the above update in the following rescaled form:
\begin{equation}
\begin{aligned}
\overline{\mathbf{X}}_i^{(k)}
&=
\frac{
\mathbf{X}_i^{(\tau_k)}
}{
\sqrt{\bar{\alpha}_{\tau_k}}
},
\qquad
\gamma_k
=
\sqrt{
\frac{
1-\bar{\alpha}_{\tau_k}
}{
\bar{\alpha}_{\tau_k}
}
},
\\
\overline{\mathbf{X}}_i^{(k+1)}
&=
\overline{\mathbf{X}}_i^{(k)}
+
\left(
\gamma_{k+1}-\gamma_k
\right)
\mathbf{E}_i^{(k)} .
\end{aligned}
\label{eq:trajectory_reparameterization}
\end{equation}
As the sampled diffusion index increases,
$\bar{\alpha}_{\tau_k}$ decreases and $\gamma_k$ increases.
Hence, Eq.~\eqref{eq:trajectory_reparameterization} advances
the observed window toward progressively noisier states. It also shows that
the predicted response determines the local evolution direction
of the rescaled trajectory, which motivates the response and
response-variation characterization introduced in the next
subsection.

Finally, the responses collected along the trajectory are
stacked into a diffusion response field:
\begin{equation}
\mathcal{E}_i
=
\left\{
\mathbf{E}_i^{(k)}
\right\}_{k=0}^{K-1}
\in
\mathbb{R}^{K\times W\times C}.
\label{eq:diffusion_response_field}
\end{equation}

\subsection{Point-wise Dual-Profile Trajectory Characterization}

Based on the diffusion response field
$\mathcal{E}_i\in\mathbb{R}^{K\times W\times C}$,
we construct timestamp-level representations of state-wise
responses and their evolution along the diffusion trajectory.

Let $E_{i,\ell,c}^{(k)}$ denote the response of variable $c$
at the $\ell$-th timestamp of window $\mathbf{X}_i$ under
sampled state $\tau_k$. We characterize each timestamp using
two complementary profiles: a trajectory response profile
(TRP) and a trajectory evolution profile (TEP).

\paragraph{Trajectory response profile.}
Under the reparameterized deterministic trajectory in
Eq.~\eqref{eq:trajectory_reparameterization}, the predicted response
determines the local trajectory direction. In the continuous
form, this relation can be expressed as
\begin{equation}
\frac{d\overline{\mathbf{X}}_i}{d\gamma}
=
\mathbf{E}_i(\gamma),
\qquad
\frac{d^2\overline{\mathbf{X}}_i}{d\gamma^2}
=
\frac{d\mathbf{E}_i}{d\gamma},
\label{eq:path_response_dynamics}
\end{equation}
where
$\mathbf{E}_i(\gamma)
=
\boldsymbol{\epsilon}_{\theta}
(\mathbf{X}_i(\gamma),t(\gamma))$.
Hence, the predicted responses characterize how the observation
evolves under the diffusion model learned from normal windows.

For the $\ell$-th timestamp, the most direct response statistic
is the signed first-power accumulation:
\begin{equation}
R_{i,\ell}^{(1)}
=
\sum_{k=0}^{K-1}
\sum_{c=1}^{C}
E_{i,\ell,c}^{(k)}.
\label{eq:first_power_trp}
\end{equation}
This statistic preserves the net response direction. However,
responses with opposite signs may cancel each other, causing
strong but heterogeneous responses to yield a small value.
We therefore extend it with the second- and third-power
statistics:
\begin{equation}
R_{i,\ell}^{(p)}
=
\sum_{k=0}^{K-1}
\sum_{c=1}^{C}
\left(
E_{i,\ell,c}^{(k)}
\right)^p,
\qquad
p\in\{1,2,3\}.
\label{eq:multi_power_trp}
\end{equation}
The first-power component preserves the signed net direction,
the second-power component measures the overall response
magnitude without sign cancellation, and the third-power
component retains the sign while emphasizing large-magnitude
responses. These are different power statistics of the same
trajectory response rather than different derivative orders.

\paragraph{Trajectory evolution profile.}
TRP characterizes responses at individual path states but does
not explicitly describe how they change along the trajectory.
According to Eq.~\eqref{eq:path_response_dynamics}, response
variation is related to curvature-associated second-order
trajectory dynamics. Directly computing
$d\mathbf{E}_i/d\gamma$, however, requires differentiating the
noise predictor and introduces additional computational cost.

We instead obtain a gradient-free approximation from adjacent
sampled states. Define a uniformly indexed path coordinate
$u_k=k/K$. Since $u_k-u_{k-1}=1/K$, a first-order Taylor
expansion gives
\begin{equation}
\mathbf{E}_i(u_k)
=
\mathbf{E}_i(u_{k-1})
+
\frac{1}{K}
\left.
\frac{d\mathbf{E}_i}{du}
\right|_{u_{k-1}}
+
\mathcal{O}(K^{-2}).
\label{eq:response_taylor}
\end{equation}
Rearranging Eq.~\eqref{eq:response_taylor}, the normalized
discrete response variation is defined as
\begin{equation}
\Delta\mathbf{E}_i^{(k)}
=
K
\left(
\mathbf{E}_i^{(k)}
-
\mathbf{E}_i^{(k-1)}
\right)
=
\left.
\frac{d\mathbf{E}_i}{du}
\right|_{u_{k-1}}
+
\mathcal{O}(K^{-1}),
\label{eq:response_variation}
\end{equation}
for $k=1,\ldots,K-1$. Since
$d\mathbf{E}_i/du
=
(d\mathbf{E}_i/d\gamma)(d\gamma/du)$,
Eq.~\eqref{eq:response_variation} provides a
parameterization-dependent finite-difference descriptor of
response evolution along the sampled path.

Analogous to TRP, the basic signed evolution statistic is
\begin{equation}
V_{i,\ell}^{(1)}
=
\sum_{k=1}^{K-1}
\sum_{c=1}^{C}
\Delta E_{i,\ell,c}^{(k)}.
\label{eq:first_power_tep}
\end{equation}
Although it captures the net evolution direction, positive and
negative variations may again cancel each other. We therefore
define the multi-power trajectory evolution profile as
\begin{equation}
V_{i,\ell}^{(p)}
=
\sum_{k=1}^{K-1}
\sum_{c=1}^{C}
\left(
\Delta E_{i,\ell,c}^{(k)}
\right)^p,
\qquad
p\in\{1,2,3\}.
\label{eq:multi_power_tep}
\end{equation}
The three components respectively describe the signed net
evolution, the overall variation magnitude, and large
sign-preserving response changes.

\paragraph{Time-resolved trajectory descriptor.}
We concatenate TRP and TEP to obtain a six-dimensional
descriptor for each timestamp:
\begin{equation}
\begin{aligned}
\mathbf{h}_{i,\ell}
&=
\left[
R_{i,\ell}^{(1)},
R_{i,\ell}^{(2)},
R_{i,\ell}^{(3)},
V_{i,\ell}^{(1)},
V_{i,\ell}^{(2)},
V_{i,\ell}^{(3)}
\right]^{\top}
\in\mathbb{R}^{6},
\\
\mathbf{H}_i
&=
\left[
\mathbf{h}_{i,1},
\ldots,
\mathbf{h}_{i,W}
\right]^{\top}
\in\mathbb{R}^{W\times6}.
\end{aligned}
\label{eq:time_resolved_descriptor}
\end{equation}

The key reformulation lies in the aggregation granularity.
Instead of aggregating diffusion states, variables, and temporal
positions into one sample-level vector, we aggregate only over
diffusion states and variables while preserving timestamps.
Consequently, $\mathbf{H}_i$ retains the locations at which
abnormal trajectory responses occur and provides localized
features for subsequent point-wise normality modeling.

\subsection{Normality Modeling and Point-wise Scoring}

The descriptor
$\mathbf{h}_{i,\ell}\in\mathbb{R}^{6}$
represents the local diffusion-trajectory behavior at the
$\ell$-th timestamp of window $\mathbf{X}_i$. We collect the
timestamp-wise descriptors extracted from anomaly-free training
windows to model normal trajectory behavior. Since the six
components may have different numerical scales, each descriptor
is standardized using the training statistics:
\begin{equation}
\widetilde{\mathbf{h}}_{i,\ell}
=
\frac{
\mathbf{h}_{i,\ell}-\boldsymbol{\mu}_{h}
}{
\boldsymbol{\sigma}_{h}+\varepsilon
},
\label{eq:descriptor_standardization}
\end{equation}
where $\boldsymbol{\mu}_{h}$ and
$\boldsymbol{\sigma}_{h}$ are the component-wise mean and
standard deviation estimated from normal training descriptors,
and $\varepsilon$ is a small constant for numerical stability.

Normal operating conditions may exhibit multiple trajectory
patterns. We therefore fit a Gaussian mixture model (GMM) to the
standardized training descriptors:
\begin{equation}
p_{\mathrm{N}}(\widetilde{\mathbf{h}})
=
\sum_{g=1}^{G}
\pi_g
\mathcal{N}
\left(
\widetilde{\mathbf{h}};
\boldsymbol{\mu}_g,
\boldsymbol{\Sigma}_g
\right),
\label{eq:normal_gmm}
\end{equation}
where $G$ is the number of mixture components, and
$\pi_g$, $\boldsymbol{\mu}_g$, and
$\boldsymbol{\Sigma}_g$ denote the mixture weight, mean, and
covariance of the $g$-th component, respectively.

For a test descriptor, the local anomaly score is defined as its
negative log-likelihood under the learned normal distribution:
\begin{equation}
a_{i,\ell}
=
-\log
p_{\mathrm{N}}
\left(
\widetilde{\mathbf{h}}_{i,\ell}
\right).
\label{eq:pointwise_anomaly_score}
\end{equation}
A larger score indicates that the corresponding timestamp
exhibits a stronger deviation from normal diffusion-trajectory
behavior. Finally, the scores from the retained valid positions
of each test window are mapped to their corresponding timestamps
on the original sequence, yielding the final point-wise anomaly
score sequence
$\mathbf{s}\in\mathbb{R}^{N_{\mathrm{te}}}$.

\begin{table}[b]
\centering
\small
\setlength{\tabcolsep}{3.8pt}
\renewcommand{\arraystretch}{1.10}

\begin{tabular}{lccrrr}
\toprule
\textbf{Dataset} &
\textbf{Entities} &
\textbf{Dim.} &
\textbf{Train \#} &
\textbf{Test \#} &
\textbf{Anom. (\%)} \\
\midrule
SMD  & 28 & 38 & 708,405 & 708,420 & 4.16  \\
PSM  & 1  & 25 & 132,481 & 87,841  & 27.76 \\
MSL  & 27 & 55 & 58,317  & 73,729  & 10.53 \\
SMAP & 55 & 25 & 135,183 & 427,617 & 12.79 \\
SWaT & 1  & 51 & 495,000 & 449,919 & 12.13 \\
\bottomrule
\end{tabular}

\caption{Statistics of the Datasets.}
\label{tab:datasets}
\end{table}

\begin{table*}[!t]
\centering
\small
\setlength{\tabcolsep}{1.2pt}
\renewcommand{\arraystretch}{1.08}

\begin{tabular*}{\textwidth}{
@{\extracolsep{\fill}}
l|ccc|ccc|ccc|ccc|ccc|c
@{}
}
\toprule
\multirow{2}{*}{\textbf{Method}}
& \multicolumn{3}{c|}{\textbf{SMD}}
& \multicolumn{3}{c|}{\textbf{PSM}}
& \multicolumn{3}{c|}{\textbf{MSL}}
& \multicolumn{3}{c|}{\textbf{SMAP}}
& \multicolumn{3}{c|}{\textbf{SWaT}}
& \multirow{2}{*}{\textbf{Avg. F1}} \\
& \textbf{P} & \textbf{R} & \textbf{F1}
& \textbf{P} & \textbf{R} & \textbf{F1}
& \textbf{P} & \textbf{R} & \textbf{F1}
& \textbf{P} & \textbf{R} & \textbf{F1}
& \textbf{P} & \textbf{R} & \textbf{F1}
& \\
\midrule

IForest
& 12.50 & 99.75 & 22.22
& 83.87 & 88.85 & 86.28
& 55.58 & 96.67 & 70.57
& 53.30 & 59.07 & 56.04
& 28.06 & 94.04 & 43.20
& 55.66 \\

ECOD
& 29.03 & 97.04 & 44.70
& 85.73 & 90.04 & 87.83
& 51.80 & 95.31 & 67.12
& 48.40 & 59.07 & 53.20
& 83.88 & 83.21 & 83.54
& 67.28 \\

\midrule

GDN
& 89.74 & 96.43 & \underline{92.45}
& 97.29 & 85.10 & 90.79
& 79.19 & 84.46 & 81.74
& 97.01 & 55.48 & 70.60
& 44.23 & 84.06 & 57.96
& 78.71 \\

TranAD
& 88.88 & 84.49 & 84.36
& 68.39 & 88.02 & 76.98
& 74.74 & 69.41 & 71.97
& 88.09 & 75.77 & 81.47
& 99.46 & 70.55 & 82.55
& 79.46 \\

TimesNet
& 88.38 & 81.55 & 84.83
& 98.51 & 96.30 & 97.40
& 89.55 & 75.29 & 81.80
& 90.09 & 56.48 & 69.43
& 91.97 & 93.52 & 92.74
& 85.24 \\

MTGFlow
& 56.10 & 81.09 & 58.90
& 91.29 & 73.43 & 78.32
& 87.12 & 41.31 & 55.15
& 74.20 & 65.36 & 69.50
& 64.06 & 88.02 & 73.84
& 67.14 \\

NPSR
& 85.24 & 79.10 & 78.69
& 65.18 & 90.72 & 75.85
& 84.86 & 94.84 & 89.57
& 73.34 & 83.58 & 78.15
& 92.34 & 87.34 & 89.77
& 82.41 \\

CATCH
& 44.32 & 97.13 & 60.87
& 96.02 & 98.26 & 97.13
& 63.77 & 90.45 & 74.80
& 86.91 & 74.66 & 80.32
& 76.39 & 96.02 & 85.09
& 79.64 \\

KAN-AD
& 86.52 & 75.81 & 80.81
& 99.35 & 92.73 & 95.93
& 90.23 & 79.37 & 84.45
& 94.14 & 90.87 & 92.47
& 94.35 & 93.21 & \underline{93.78}
& 89.49 \\

\midrule

D$^{3}$R
& 96.25 & 70.71 & 81.53
& 99.25 & 85.20 & 91.69
& 93.76 & 76.10 & 84.01
& 91.73 & 97.43 & 94.49
& 92.75 & 91.74 & 92.24
& 88.79 \\

DiffAD
& 77.65 & 83.07 & 79.21
& 95.87 & 88.35 & 91.96
& 93.86 & 91.37 & \textbf{92.60}
& 95.81 & 97.44 & \textbf{96.22}
& 99.37 & 78.46 & 87.86
& 89.61 \\

ImDiffusion
& 95.21 & 94.30 & \textbf{94.47}
& 98.38 & 96.67 & \underline{97.51}
& 86.54 & 90.64 & 88.51
& 87.41 & 94.73 & 90.90
& 94.26 & 84.82 & 89.20
& \underline{92.12} \\

\midrule

\textbf{Ours}
& 90.63 & 93.86 & 91.68
& 97.89 & 99.02 & \textbf{98.45}
& 89.18 & 95.49 & \underline{92.14}
& 92.24 & 98.28 & \underline{95.16}
& 96.92 & 97.78 & \textbf{97.34}
& \textbf{94.95} \\

\bottomrule
\end{tabular*}

\caption{Point-adjusted anomaly detection performance on five real-world datasets.
All results are reported in percentages.
The best and second-best F1 scores are highlighted in bold and underlined, respectively.}
\label{tab:main_results}
\end{table*}

\section{Experiments}

\subsection{Experimental Setup}

\paragraph{Datasets.}
We evaluate DREP on five real-world MTSAD datasets:
SMD~\cite{Su2019OmniAnomaly}, PSM~\cite{abdulaal2021practical},
MSL and SMAP~\cite{Hundman2018LSTM}, and
SWaT~\cite{mathur2016swat}.
Their statistics are summarized in Table~\ref{tab:datasets}, where
Entities and Dim. denote the numbers of independent time series and
variables, respectively.

\paragraph{Baselines.}
We compare DREP with twelve representative anomaly detection methods, including the classical detectors IForest and ECOD~\cite{Liu2008IsolationForest,Li2023ECOD}; the graph- and flow-based methods GDN and MTGFlow~\cite{Deng2021GDN,Zhou2023MTGFlow}; the deep temporal modeling methods TimesNet, TranAD, NPSR, CATCH, and KAN-AD~\cite{Wu2023TimesNet,Tuli2022TranAD,Lai2023NPSR,Wu2025CATCH,Zhou2025KANAD}; and the diffusion-based methods D$^3$R, DiffAD, and ImDiffusion~\cite{D3R2023,DiffAD2023,ImDiffusion2023}.

\paragraph{Implementation Details.}
All experiments are implemented in PyTorch on a single NVIDIA RTX
4090 GPU. We use Adam with a learning rate of \(10^{-3}\) and a
batch size of 12. The window length and stride are set to 100 and
50, respectively, while \(T=50\) and \(K=10\). Results are averaged
over three runs, with further details provided in the supplementary
material.

\paragraph{Evaluation Metrics.}
Following prior diffusion-based TSAD studies
\cite{ImDiffusion2023,DiffAD2023,MODEM2025}, we report
point-adjusted Precision (P), Recall (R), and F1, using F1 as the
primary metric. Under point adjustment, an anomaly segment is
counted as detected if at least one timestamp within it is correctly
identified.

\subsection{Main Results}

Table~\ref{tab:main_results} reports the point-adjusted anomaly detection results on five real-world datasets.
DREP achieves the highest average F1-score of 94.95\%, outperforming the second-best method, ImDiffusion, by 2.83 percentage points.
It obtains the best F1-scores on PSM and SWaT, reaching 98.45\% and 97.34\%, respectively.
Compared with the strongest non-diffusion baseline, KAN-AD, DREP improves the average F1-score by 5.46 percentage points.

Compared with the diffusion-based methods, DREP improves the average F1-score over D$^3$R, DiffAD, and ImDiffusion by 6.16, 5.34, and 2.83 percentage points, respectively.
These methods mainly detect anomalies from reconstruction or imputation errors, whereas DREP evaluates whether the timestamp-wise responses and their changes follow the diffusion behavior learned from normal data.
The consistent improvements over these diffusion-based methods indicate that intermediate diffusion responses provide useful anomaly information beyond estimation errors.

DREP does not achieve the best result on every dataset.
ImDiffusion performs better on SMD, while DiffAD slightly outperforms DREP on MSL and SMAP.
This indicates that different anomaly detection criteria may have different strengths across datasets.
Despite these dataset-specific differences, DREP achieves the highest average F1-score, demonstrating strong overall performance across different application domains.

\subsection{Ablation Study}

\begin{table}[t]
\centering
\small
\setlength{\tabcolsep}{2.0pt}
\renewcommand{\arraystretch}{1.08}

\begin{tabular*}{\columnwidth}{
@{\extracolsep{\fill}}
lrrrrrr
@{}
}
\toprule
\textbf{Variant}
& \multicolumn{1}{c}{\textbf{SMD}}
& \multicolumn{1}{c}{\textbf{PSM}}
& \multicolumn{1}{c}{\textbf{MSL}}
& \multicolumn{1}{c}{\textbf{SMAP}}
& \multicolumn{1}{c}{\textbf{SWaT}}
& \multicolumn{1}{c}{\textbf{Avg.}} \\
\midrule
Final Recon.
& 82.65 & 94.72 & 88.30 & 92.88 & 86.64 & 89.04 \\

Global Agg.
& 59.92 & 87.76 & 53.47 & 74.78 & 83.90 & 71.97 \\

First-order
& 91.79 & 97.99 & 89.35 & 94.97 & 90.64 & 92.95 \\

TRP Only
& 87.57 & 98.81 & 89.25 & 94.48 & 97.24 & 93.47 \\

TEP Only
& 92.71 & 98.59 & 87.99 & 90.65 & 97.38 & 93.47 \\

\midrule
\textbf{Full Model}
& 91.68 & 98.45 & 92.14 & 95.16 & 97.34
& \textbf{94.95} \\
\bottomrule
\end{tabular*}

\caption{Ablation results of different path descriptor variants
on five datasets measured by point-adjusted F1 scores.}
\label{tab:ablation}
\end{table}

To evaluate the proposed anomaly criterion and descriptor design,
we compare six variants in Table~\ref{tab:ablation}.
\emph{Final Reconstruction Error} uses the final reconstruction
error as the anomaly score.
\emph{Global Aggregation} averages the six-dimensional descriptors
across timestamps.
\emph{First-order Statistics} retains only the first-order TRP and
TEP terms, while \emph{TRP Only} and \emph{TEP Only} retain one
profile each.
The \emph{Full Model} combines all timestamp-preserving TRP and
TEP statistics.

\textbf{Path-wise vs. Estimation-Error Scoring.}
Replacing \emph{Final Reconstruction Error} with the
\emph{Full Model} improves the average F1-score from 89.04\% to
94.95\%, with consistent improvements across all five datasets.
This result supports using responses across diffusion states and
their evolution as anomaly evidence beyond final reconstruction
errors.

\textbf{Timestamp Preservation.}
\emph{Global Aggregation} decreases the average F1-score from
94.95\% to 71.97\%, despite retaining the same six path statistics
as the \emph{Full Model}.
The substantial performance drop demonstrates that preserving
timestamp locations is critical for point-wise anomaly detection.

\textbf{Descriptor Composition.}
\emph{First-order Statistics} achieves an average F1-score of
92.95\%, outperforming \emph{Final Reconstruction Error} by
3.91 percentage points.
Adding the second- and third-power terms further improves the
average F1-score to 94.95\%.
\emph{TRP Only} and \emph{TEP Only} both achieve 93.47\%, whereas
their combination yields the best average performance, confirming
the complementarity of state-wise responses and cross-state
changes.

\subsection{Parameter Sensitivity}

\begin{figure}[t]
    \centering
    \includegraphics[width=\columnwidth,keepaspectratio]
    {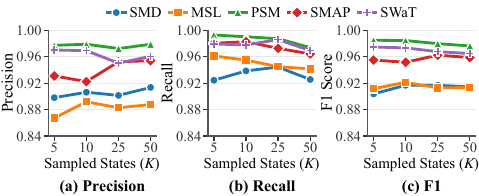}
    \caption{
    Sensitivity to the number of sampled diffusion states $K$
    on five datasets in terms of Precision, Recall, and F1 score.
    Each point reports the mean over three runs.
    }
    \label{fig:sampled_states_sensitivity}
\end{figure}

The number of sampled diffusion states \(K\) determines the
resolution of the retained trajectory. We vary \(K\) in
\(\{5,10,25,50\}\) while fixing \(T=50\). As shown in
Figure~\ref{fig:sampled_states_sensitivity}, although Precision
and Recall vary slightly, the F1 scores remain generally stable
across all settings. A small \(K\) provides a coarser description
of response evolution, whereas increasing \(K\) to 25 or 50
provides no consistent improvement. \(K=10\) achieves strong and
stable performance across datasets and is therefore used by
default, indicating that a small number of sampled states is
sufficient to capture the main diffusion-response patterns.

\subsection{Visualization Analysis}

\begin{figure}[!t]
    \centering
    \includegraphics[width=\columnwidth]{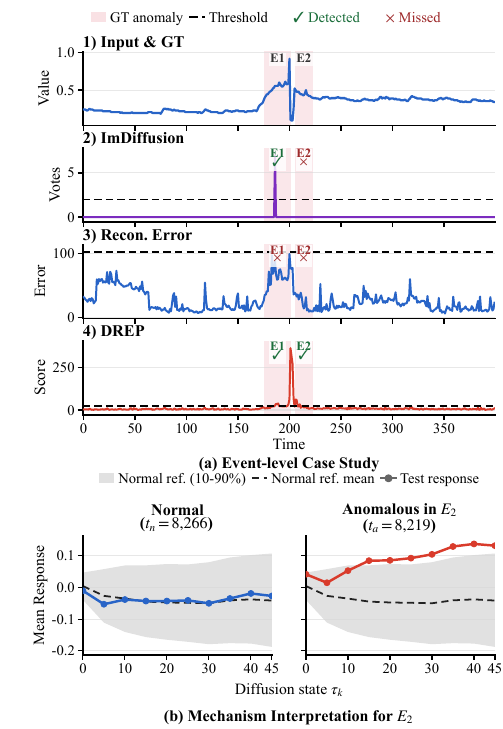}
    \caption{
Case study on SMD.
(a) Detection results of ImDiffusion, Final Reconstruction Error,
and DREP on \(E_1\) and \(E_2\).
(b) Diffusion responses of normal and anomalous timestamps from
\(E_2\).
}
    \label{fig:event_case}
\end{figure}

Figure~\ref{fig:event_case}(a) compares three anomaly criteria on
two ground-truth events. ImDiffusion~\cite{ImDiffusion2023} detects
\(E_1\) through multi-step imputation voting but misses \(E_2\),
while Final Reconstruction Error misses both events because the
corresponding errors remain below the detection threshold. In
contrast, DREP successfully detects both \(E_1\) and \(E_2\).

Figure~\ref{fig:event_case}(b) further explains the detection of
\(E_2\). The normal timestamp remains close to the reference mean
and largely within the normal range, whereas the anomalous timestamp
deviates clearly across multiple diffusion states. This case shows
that diffusion-path responses can reveal anomalous behavior even
when reconstruction or imputation errors are insufficient for
detection.

\section{Conclusion}

Existing diffusion-based MTSAD methods mainly rely on final or
aggregated estimation errors, potentially overlooking discriminative
response evolution across diffusion states. We proposed DREP, which
models timestamp-preserving responses and cross-state changes along
deterministic data-to-noise trajectories through Trajectory Response
and Evolution Profiles. Experiments on five real-world datasets show
that DREP achieves the highest average F1 score among the compared
methods, validating its effectiveness for point-wise MTSAD across
diverse real-world settings.

\bibliography{aaai2027}


\end{document}